\documentclass[acmsmall,screen,nonacm]{acmart}
\usepackage{amsmath,amssymb,booktabs,graphicx}
\setcopyright{none}
\acmJournal{AILET}
\acmYear{2026}
\acmDOI{}
\newcommand{\asinh}{\operatorname{asinh}}

\title[Forecast Error Retrieval]{Retrieving Historical Forecast Errors for Time Series Anomaly Detection}
\author{Manikandan Ravikiran}
\makeatletter
\if@ACM@nonacm
  \let\@ACM@checkaffil\@empty
\fi
\makeatother
\affiliation{\institution{NVIDIA}}
\email{mravikiran@nvidia.com}
\author{Aditi Gautam}
\affiliation{\institution{NVIDIA}\city{Santa Clara}\state{CA}\country{USA}}
\email{adgautam@nvidia.com}
\renewcommand{\shortauthors}{Ravikiran and Gautam}
\begin{abstract}
A forecaster may repeatedly miss the same peak during normal operation. An anomaly detector that ranks errors by magnitude can then overlook a smaller error with no historical precedent. We propose predictive discrepancy retrieval (PDR), which compares errors in the predicted value and local shape with errors recorded in an unlabeled history of the target series. A geometric bound gives sufficient conditions for a smaller error to outrank a recurrent one. Across three frozen forecasters and three benchmark tracks, PDR consistently improves mean volume under the precision--recall surface (VUS-PR) over likelihood scoring. With Chronos-2, it raises VUS-PR from 0.4147 to 0.5023 on univariate TSB-AD, from 0.3395 to 0.3686 on multivariate TSB-AD and from 0.2929 to 0.3355 on mTSBench. When we hold the search rule fixed, observed window statistics achieve the highest mean on both TSB-AD tracks and raw forecast errors lead on mTSBench.
\end{abstract}
\begin{document}
\maketitle
\section{Introduction}

Suppose a forecaster repeatedly underestimates the morning peak in electricity demand. A detector that ranks deviations by magnitude may flag the peak every day. A smaller deviation during a flat night can be more revealing. The previous mornings offer a clue. At each peak the forecaster may miss both the level and the local range in much the same way. What should a detector remember about its past mistakes?

A classical approach fits a distribution to vectors of prediction errors~\cite{malhotra2015prediction}. When a forecaster transfers to another series, the distribution of its errors can change. The new series may come with an unlabeled operating history, enough to look up past mistakes without updating the forecasting model. Existing methods retrieve similar observations~\cite{Sarfraz2024}, subsequences~\cite{Yeh_2016}, learned patches~\cite{park2026paanopatchbasedrepresentationlearning} or intermediate features of a forecaster~\cite{han2025leveragingintermediaterepresentationstime}. Time-RCD uses relative context discrepancy~\cite{lan2026foundationmodelszeroshottime}. We study recurrence in the errors of a frozen forecaster.

We introduce \emph{predictive discrepancy retrieval} (PDR). At each timestamp we record errors in the predicted value and in the local shape of the predicted continuation. We reuse the point and shape models of PoSE~\cite{pose_companion}, which scores these quantities by a weighted Gaussian negative log likelihood. Two errors can have the same likelihood score while differing in how much of the penalty comes from local variability, level or range. A search over scalar scores treats such errors as interchangeable. PDR stores their standardized magnitudes separately, so a close match must account for how the error is distributed across coordinates.

Following the distinction between prediction and scoring~\cite{Garg_2022}, we ask two questions. Given the same fitted forecasts, does searching past errors improve on likelihood scoring? Given the same history and search rule, which representation should the detector store? We derive a condition for retrieval to rank a smaller error above a recurrent one and examine both questions across three forecasters and three benchmark tracks.
\section{Predictive discrepancy retrieval}\label{sec:method}

Let $X\in\mathbb R^{T\times C}$ have a prescribed unlabeled history $R\in\mathbb R^{M\times C}$, either a separate record or a prefix of $X$. We apply the same fixed map to both sequences after standardizing each channel with the first $M-\lfloor0.2M\rfloor$ samples of $R$. We encode each timestamp by its point and shape errors and compare it with the historical encodings.

\paragraph{Conditional errors.}
Consider one channel and index leads from zero. At origin $o$, the forecaster uses only $x_{<o}$ and the source-fitted point model gives a corrected forecast $\mu\in\mathbb R^{96}$ and residual covariance $AA^\top$. For $t=o+h$, $0\le h<96$, let $r_h=x_t-\mu_h$. Define $\tilde x^{(o)}_i=x_i$ for $i<o$ and $\tilde x^{(o)}_i=\mu_{i-o}$ for $o\le i\le t$. With $g$ returning mean, population standard deviation, range, minimum, maximum and mean absolute first difference, put
\begin{equation}
 d_\ell=g(x_{t-\ell+1:t})-g(\tilde x^{(o)}_{t-\ell+1:t}),\qquad
 y_h=(r_h,d_8,d_{32},d_{96},d_{256}) .
 \label{eq:descriptor}
\end{equation}
We use $\ell\in\{8,32,96,256\}$ and inclusive indices. At lead three the 32-sample windows share their first 28 values. The temporal model supplies the mean $m_h$ and covariance $B_hB_h^\top$ of the standardized descriptor given the forecast context and lead. For source center $a$ and scale $s$, solve
\begin{equation}
 Au=r,\qquad B_h e_h=(y_h-a)\oslash s-m_h,\qquad
 w_{o,t}=(u_h,e_{h,1:24}).
 \label{eq:white}
\end{equation}
Here $\oslash$ denotes componentwise division and both factors are lower triangular. The point innovation $u_h$ uses residuals only through $h$. Each subsequent shape coordinate is conditional on the point residual through $e_{h,0}$. We replace $e_{h,0}$ by $u_h$ after solving.

\paragraph{From overlapping forecasts to one vector.}
Origins start at index 1, advance by 12 and use 384 past samples. We pad short contexts on the left with the first observation. For the origins $\mathcal O_t$ covering $t$, set $Q_{tcj}=|\mathcal O_t|^{-1}\sum_{o\in\mathcal O_t}w_{o,t,c,j}^2$. Let $C_t$ contain the $\lceil C/4\rceil$ channels with largest $\sum_j Q_{tcj}$. Define
\begin{equation}
 v_{tj}^2=\frac{1}{|C_t|}\sum_{c\in C_t}Q_{tcj},\qquad
 b_{tj}=\begin{cases}
 v_{t0},& j=0,\\
 \sqrt{\lambda_j}\,\asinh(v_{tj}),&1\le j\le24,
 \end{cases}
 \label{eq:map}
\end{equation}
where $v_{tj}\ge0$ and $\lambda_j$ is $0.5$ for the two shorter scales and $0.1$ for the two longer ones. The transform compresses large shape errors. Pooling discards signs and channel identities.

\paragraph{Historical score.}
Let $\mathcal B$ index all historical vectors $b_i^R$, capped at 10,000 by uniform sampling without replacement. We exclude the query timestamp itself when present. With $k=3$ and $\eta$ the median squared distance of 4,096 sampled history pairs (floor $10^{-8}$), the score is
\begin{equation}
 S(b)=\frac{1}{k\eta}\min_{\substack{I\subseteq\mathcal B\\ |I|=k}}
       \sum_{i\in I}\|b-b_i^R\|_2^2,\qquad S_t=S(b_t^X).
 \label{eq:score}
\end{equation}
At $t=0$ we use the fixed neutral score from source validation. The scale $\eta$ preserves the ordering of all retrieval scores. To see what this neighbour search~\cite{Angiulli_2002} retains, consider a single channel. PoSE averages weighted likelihood penalties over origins. Its score simplifies to
\begin{equation}
 E_t=K_t+\frac{1}{16.4}\Big(v_{t0}^2+\sum_{j=1}^{24}\lambda_jv_{tj}^2\Big),
 \label{eq:energy}
\end{equation}
where $K_t$ collects log scales and constants. Redistributing a fixed quadratic penalty between equally weighted coordinates leaves $E_t$ unchanged at fixed $K_t$. Such a redistribution can change the direction of $b_t$ and hence its distance to the history.

\begin{proposition}[Recurrence and separation]\label{prop:gap}
Fix a common eligible history. Suppose $k$ vectors lie within distance $\varepsilon$ of $b$. For a second nonzero query $b'$, suppose at most $j<k$ historical vectors have cosine similarity with $b'$ above $\rho\in[0,1]$, assigning zero similarity to a zero vector. Then
\begin{equation}
 \eta\big[S(b')-S(b)\big]\ \ge\
 (1-j/k)(1-\rho^2)\|b'\|_2^2-\varepsilon^2.
 \label{eq:gap}
\end{equation}
\end{proposition}
\begin{proof}
The $k$ close matches give $\eta S(b)\le\varepsilon^2$. Write $q=\|b'\|_2$. Each reference of norm $r$ and cosine at most $\rho$ has squared distance at least
$q^2+r^2-2qr\rho=(r-q\rho)^2+q^2(1-\rho^2)$.
Any $k$ neighbours include at least $k-j$ such references. Averaging gives the bound.
\end{proof}

For $k=3$, suppose at most one historical vector has cosine above $1/2$ with $b'$. Then $\|b'\|_2>\sqrt{2}\,\varepsilon$ suffices for $S(b')>S(b)$, even when $\|b'\|_2<\|b\|_2$. The bound is sharp for nonnegative vectors. It requires no independence between timestamps. Whether the ordering helps detect anomalies depends on which errors recur.
\section{Experiments}\label{sec:results}

\subsection{Benchmark comparison}
We use Chronos-2~\cite{ansari2025chronos2univariateuniversalforecasting}, Toto-2~\cite{khwaja2026toto20timeseries} and TimesFM-2.5~\cite{das2024decoderonlyfoundationmodeltimeseries} as frozen forecasters. For each, we fit the point and shape models on 243 univariate histories from six EasyTSAD datasets~\cite{si2024timeseriesbenchindustrialgradebenchmarktime} with seeds 0, 1 and 2. PoSE and PDR share these fitted models. The target history supplies normalization and retrieval examples. No target label enters either score.

\begin{table}[!htb]
\caption{Whole-file VUS-PR on TSB-AD-U (350 files), TSB-AD-M (180) and mTSBench (344). We average over three source seeds and weight files equally. Bold marks the highest mean among the five rules shown. $\Delta$ is PDR minus PoSE, computed before rounding. Table~\ref{tab:history} varies the stored representation.}
\label{tab:main}
\centering\footnotesize
\setlength{\tabcolsep}{2pt}
\begin{tabular*}{\linewidth}{@{\extracolsep{\fill}}llrrrrrr@{}}
\toprule
& & \multicolumn{2}{c}{Direct} & \multicolumn{2}{c}{Offline search} & History & \\
\cmidrule(lr){3-4}\cmidrule(lr){5-6}\cmidrule(lr){7-7}
Benchmark & Forecaster & SE & PoSE & Errors & Joint & PDR & $\Delta$\\\midrule
TSB-AD-U & Chronos-2 & 0.3288 & 0.4147 & 0.4541 & 0.4637 & \textbf{0.5023} & $+0.0876$ \\
 & Toto-2 & 0.3278 & 0.4228 & 0.4350 & 0.4263 & \textbf{0.5079} & $+0.0851$ \\
 & TimesFM-2.5 & 0.3262 & 0.4148 & 0.4191 & 0.3409 & \textbf{0.5103} & $+0.0956$ \\
\midrule
TSB-AD-M & Chronos-2 & 0.3182 & 0.3395 & 0.3678 & \textbf{0.3692} & 0.3686 & $+0.0291$ \\
 & Toto-2 & 0.3102 & 0.3401 & 0.3517 & 0.3369 & \textbf{0.3730} & $+0.0329$ \\
 & TimesFM-2.5 & 0.3071 & 0.3371 & 0.3176 & 0.2717 & \textbf{0.3707} & $+0.0336$ \\
\midrule
mTSBench & Chronos-2 & 0.2754 & 0.2929 & 0.3102 & 0.3089 & \textbf{0.3355} & $+0.0427$ \\
 & Toto-2 & 0.2717 & 0.2897 & 0.2982 & 0.2758 & \textbf{0.3349} & $+0.0452$ \\
 & TimesFM-2.5 & 0.2724 & 0.2880 & 0.2885 & 0.2474 & \textbf{0.3364} & $+0.0484$ \\
\bottomrule
\end{tabular*}
\end{table}

Table~\ref{tab:main} compares five rules. Squared error (SE) uses the original forecast. PoSE ranks points by negative log likelihood and PDR uses Eq.~\eqref{eq:score}. Two offline controls search the scored series, including future observations. Both use isolation forests~\cite{Liu_2008} to select candidate windows. The Errors control compares discrepancy vectors. Joint adds the distance between observed features before selecting neighbours.

\paragraph{Evaluation protocol.}
Both native evaluators compute VUS-PR~\cite{paparrizos2022volume} over 250 thresholds. TSB-AD~\cite{liu2024elephant} uses the recorded buffer for each file and scores the entire series, including its reference prefix. Within the prefix a query can match a later timestamp, so this evaluation is retrospective. mTSBench~\cite{zhou2026mtsbenchbenchmarkingmultivariatetime} supplies a separate history and uses a buffer of 100. All three tracks informed method development.

\paragraph{Does retrieval improve on likelihood scoring?}
PDR improves the mean over PoSE in all nine comparisons. With Chronos-2 on TSB-AD-U, the mean gain is 0.0876. PDR wins on 251 files, loses on 84 and ties on 15. The paired 95\% bootstrap interval is $[0.0703,0.1057]$. We average the three seed differences per file and resample files 20,000 times. Intervals are nominal and files from the same dataset may be dependent. Removing 171 files whose dataset families occur in the source pool leaves a gain of 0.0702. On all 350 files PDR gains 0.0483 over offline error retrieval.

The multivariate gains depend on dataset composition. Omitting MITDB and SVDB reduces the Chronos-2 gain over PoSE from 0.0291 to 0.0029 on TSB-AD-M and from 0.0427 to 0.0092 on mTSBench. On TSB-AD-U, every forecaster retains a gain of at least 0.061 after removing any two datasets. In the original analysis, six of nine comparisons with PoSE give $p<0.05$ in two-sided Wilcoxon signed-rank tests after Holm correction over 504 comparisons. All three exceptions occur on TSB-AD-M.

\subsection{What should a detector store?}\label{sec:what}
We compare four representations post hoc using identical reference timestamps, self-exclusion and three-neighbour search. Each representation uses its own distance scale $\eta$. The scalar control stores the PoSE score. The observed control averages the normalized channels at each timestamp and applies $g$ from Eq.~\eqref{eq:descriptor} to trailing windows of 8, 32, 96 and 256 samples. It standardizes these 24 coordinates with source means and scales. No forecast enters these coordinates. The raw error control substitutes the original prediction for $\mu$ in Eq.~\eqref{eq:descriptor} and applies the same pooling and transform as PDR. PDR corrects the forecast and whitens the errors before pooling. At the first timestamp, all four searches return the same fixed score from the corresponding checkpoint.

\begin{table}[!htb]
\caption{Whole-file VUS-PR for historical retrieval. Scalar stores PoSE scores, Observed stores window statistics and Raw stores uncorrected errors. The Observed column repeats one shared result per track. Bold marks the largest mean in each row. $\Delta_{\mathrm{raw}}$ is PDR minus Raw. Dashes mark missing scalar results on one mTSBench file at two seeds.}
\label{tab:history}
\centering\footnotesize
\setlength{\tabcolsep}{2pt}
\begin{tabular*}{\linewidth}{@{\extracolsep{\fill}}llrrrrr@{}}
\toprule
Benchmark & Forecaster & Scalar & Observed & Raw & PDR & $\Delta_{\mathrm{raw}}$\\\midrule
TSB-AD-U & Chronos-2 & 0.4028 & \textbf{0.5203} & 0.4863 & 0.5023 & $+0.0160$ \\
 & Toto-2 & 0.4140 & \textbf{0.5203} & 0.4941 & 0.5079 & $+0.0138$ \\
 & TimesFM-2.5 & 0.4069 & \textbf{0.5203} & 0.4966 & 0.5103 & $+0.0138$ \\
\midrule
TSB-AD-M & Chronos-2 & 0.3326 & \textbf{0.3976} & 0.3962 & 0.3686 & $-0.0276$ \\
 & Toto-2 & 0.3346 & \textbf{0.3976} & 0.3890 & 0.3730 & $-0.0160$ \\
 & TimesFM-2.5 & 0.3327 & \textbf{0.3976} & 0.3966 & 0.3707 & $-0.0260$ \\
\midrule
mTSBench & Chronos-2 & --- & 0.3315 & \textbf{0.3555} & 0.3355 & $-0.0199$ \\
 & Toto-2 & --- & 0.3315 & \textbf{0.3482} & 0.3349 & $-0.0133$ \\
 & TimesFM-2.5 & --- & 0.3315 & \textbf{0.3568} & 0.3364 & $-0.0205$ \\
\bottomrule
\end{tabular*}
\end{table}

\paragraph{How much do the fitted errors add?}
On TSB-AD-U with Chronos-2, retrieving scalar scores lowers VUS-PR from 0.4147 to 0.4028. Raw errors reach 0.4863, accounting for 0.0716 of the 0.0876 gain over PoSE. PDR adds 0.0160 over raw errors, with a paired 95\% interval of $[0.0026,0.0297]$. That gain reflects the size of the improvements. PDR wins on 165 files, loses on 170 and ties on 15. For Toto-2 and TimesFM-2.5, the intervals for the mean gain include zero. Raw errors outperform PDR on both multivariate tracks for every forecaster (Table~\ref{tab:history}).

\clearpage
\begin{figure}[!t]
\centering
\includegraphics[width=\linewidth]{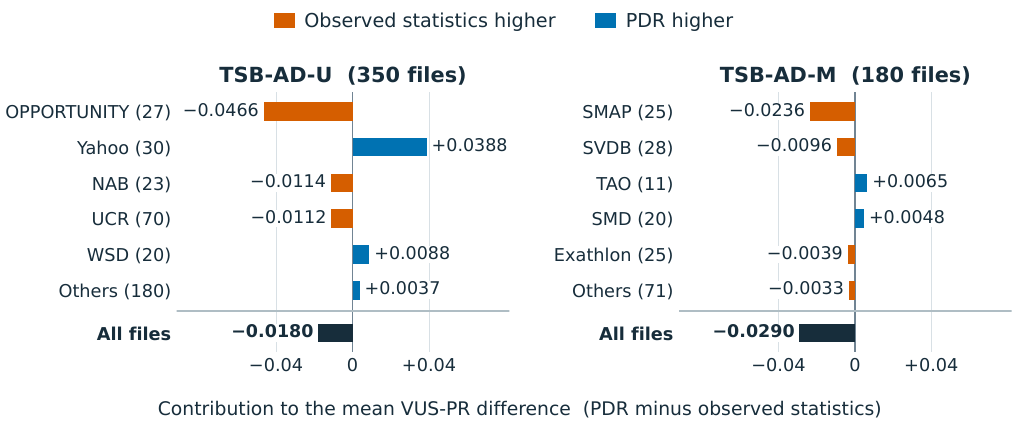}
\caption{Chronos-2 on TSB-AD. Each dataset contributes its mean VUS-PR difference multiplied by its share of files. We show the five largest contributions by absolute value and combine the rest under Others. Parentheses give file counts. Positive values favor PDR.}\label{fig:contributions}
\Description{On the univariate track OPPORTUNITY contributes minus 0.0466 and Yahoo contributes plus 0.0388. On the multivariate track SMAP contributes minus 0.0236 of the total difference of minus 0.0290.}
\end{figure}

\paragraph{Which datasets favor observed statistics?}
With Chronos-2, observed statistics beat PDR on 187 of 350 univariate files, including all 27 OPPORTUNITY files (0.7614 versus 0.1575). PDR wins on 26 of 30 Yahoo files (0.8563 versus 0.4036). The mean difference of $-0.0180$ for PDR becomes $+0.0310$ without OPPORTUNITY or $-0.0621$ without Yahoo (Fig.~\ref{fig:contributions}). On TSB-AD-M, observed statistics win on 96 of 180 files. They win on 20 of 25 SMAP files, averaging 0.4715 against 0.3014. Excluding SMAP reduces the deficit from 0.0290 to 0.0062. For the complete tracks, the paired 95\% intervals for PDR minus observed statistics are $[-0.0501,0.0145]$ on TSB-AD-U and $[-0.0562,-0.0033]$ on TSB-AD-M. Comparing Raw with PDR shows that the fitted transformation narrows the gap on univariate OPPORTUNITY (0.1010 to 0.1575) but widens it on multivariate SMAP (0.3795 to 0.3014). We vary correction and whitening together and cannot attribute either change to one step alone.

\section{Discussion and Conclusion}
An unusual observation can be predictable. After a sustained level shift, forecasts may track the new level accurately while the observed window means remain far from any historical match. Conversely, a familiar peak at an unusual hour can have close matches in observation space and unprecedented forecast errors. These mechanisms can reverse the rankings, though aggregate scores cannot establish which one explains a particular file. For multivariate inputs the comparison also changes channel aggregation. Observed statistics summarize the channel mean, while PDR selects the quarter of channels with the largest error energy. This choice can emphasize isolated sensor faults or amplify a noisy channel. The univariate source histories offer no examples of this trade-off. Matching channel pooling would help isolate the effect of subtracting the forecast. The reference period also matters. Three neighbours can come from a single episode. If an unlabeled fault recurs, close matches to the first episode can suppress its score (Proposition~\ref{prop:gap}). PDR improves on likelihood scoring with the same fitted forecasts across all nine comparisons. Correction and whitening improve on raw error retrieval only on univariate TSB-AD. A comparison with likelihood scoring alone would miss how much a detector can gain simply by retrieving observed window statistics.
\clearpage

\end{document}